\PassOptionsToPackage{hyperfootnotes=false}{hyperref}
\documentclass[a4paper,fleqn]{cas-sc}

\usepackage[numbers,sort&compress]{natbib}
\usepackage{amsmath,amsfonts}
\usepackage{array}
\usepackage{booktabs}
\usepackage{multirow}
\usepackage[table]{xcolor}
\usepackage{url}
\ExplSyntaxOn
\RenewDocumentCommand \emailauthor { m m }
  {
    \int_gincr:N \g_ead_int
    \seq_gput_right:Nn \g_stm_ead_seq
      {{\ttfamily\nolinkurl{#1}}\parsename{#2}\space(\eadauthor)}
  }
\RenewDocumentCommand \orcidauthor { m m }
  {
    \seq_gput_right:Nn \g_stm_orcid_seq
      {{\ttfamily\nolinkurl{#1}}\parsename{#2}\space(\eadauthor)}
  }
\ExplSyntaxOff

\newcommand{\sysname}{AttrDebias}
\providecommand{\IEEEPARstart}[2]{#1#2}

\begin{document}
\let\WriteBookmarks\relax
\def\floatpagepagefraction{1}
\def\textpagefraction{.001}

\shorttitle{Steering Biased Neurons in Vision-Language Models}
\shortauthors{Y. Lin et~al.}

\title[mode=title]{Steering Biased Neurons in Vision-Language Models across Multiple Tasks}

\author[1]{Yujie Lin}[orcid=0009-0001-0937-6667]
\ead{linyujie@stu.xmu.edu.cn}

\author[2]{Min Zhang}[orcid=0000-0002-3895-5510]
\ead{zhangmin2021@hit.edu.cn}

\author[1]{Jinsong Su}[orcid=0000-0001-5606-7122]
\cormark[1]
\ead{jssu@xmu.edu.cn}

\affiliation[1]{organization={School of Informatics, Xiamen University},
                 city={Xiamen},
                 postcode={361000},
                 country={China}}

\affiliation[2]{organization={Institute of Computing and Intelligence, Harbin Institute of Technology},
                 city={Shenzhen},
                 postcode={518000},
                 country={China}}

\cortext[cor1]{Corresponding author}

\begin{abstract}
Vision-language models (VLMs) have demonstrated remarkable capabilities by
learning shared representations between visual and linguistic modalities.
However, these representations may also encode undesirable associations
between semantic concepts and spurious attributes, leading to biased behaviors
in downstream applications. Existing VLM debiasing approaches mainly rely on
global representation projection, prompt modification, or model fine-tuning,
which may remove useful semantic information or require additional parameter
updates. In this paper, we propose \sysname{}, an attribution-guided
inference-time debiasing framework that mitigates bias by selectively
intervening on sparse representation neurons. Our key insight is that biased
behaviors are not uniformly distributed across the representation space but are
often associated with a small subset of neurons that encode
sensitive-attribute information. To identify these neurons, we introduce bias
integrated gradients (Bias-IG), which attributes sensitive-attribute prediction
to individual representation neurons. For scenarios where task labels are
available, we further introduce semantic integrated gradients (Semantic-IG) to
identify task-relevant semantic neurons and reinforce useful information. Based
on these attribution results, \sysname{} performs a lightweight neuron
intervention during inference while keeping the pretrained VLM parameters,
prompts, and downstream pipelines unchanged. Extensive experiments on multiple
VLM backbones and downstream applications demonstrate that \sysname{}
effectively reduces biased behaviors while preserving task utility, providing
a unified and training-free solution for debiasing vision-language models.
\end{abstract}


\maketitle

\section{Introduction}
\label{sec:introduction}

\begin{figure*}
    \centering
    \includegraphics[width=0.98\textwidth]{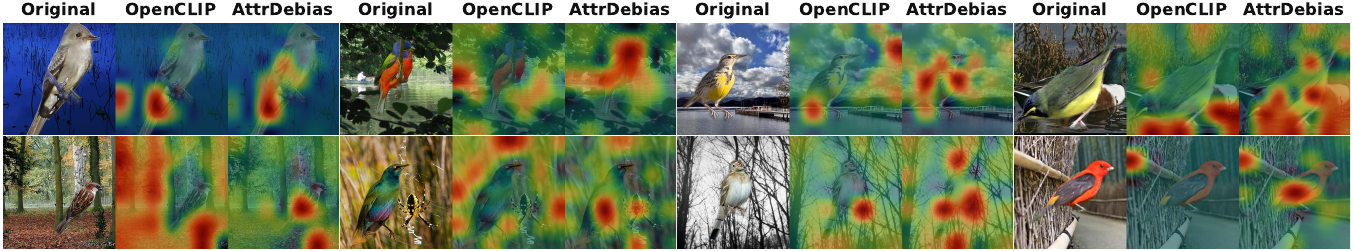}
    \caption{Spurious attribute reliance in vision-language models.
    Although the target concept is the bird category, pretrained VLMs may
    exploit irrelevant background cues, such as water or land environments,
    leading to biased predictions. This phenomenon motivates our extension
    from language-only attribution analysis to multimodal neuron-level
    debiasing, where bias-related representation neurons are identified and
    selectively intervened.}
    \label{fig:waterbirds}
\end{figure*}

\IEEEPARstart{V}{ision}-language models (VLMs)~\citep{radford2021learning,ilharco2021openclip,labs2025flux}
have emerged as a powerful paradigm for connecting visual information with
natural language. By learning aligned multimodal representations, a single
pretrained model can transfer knowledge across diverse applications, including
classification, retrieval, captioning, and generation, without task-specific
training. However, the same representation alignment that enables the
generalization capability of VLMs can also encode undesirable associations
between semantic concepts and task-irrelevant attributes, such as gender, race,
background, nationality, and other demographic
cues~\citep{chuang2023debiasing,seth2023dear,jung2024unified,lin2026bidirectional}.
Consequently, biases inherited from large-scale pretraining data may be
implicitly activated during downstream inference. For example, a model may
rely on background information instead of object semantics for recognition,
prefer certain demographic groups during cross-modal matching, or generate
stereotypical content for neutral
prompts~\citep{Sagawa2020Distributionally,chuang2023debiasing,jung2024unified}.
As illustrated in Fig.~\ref{fig:waterbirds}, we use gradient-weighted class
activation mapping (Grad-CAM)~\citep{selvaraju2017grad} to visualize the image
regions that contribute most strongly to model predictions. The resulting
activation maps show that pretrained VLMs may exploit spurious correlations
between semantic concepts and irrelevant visual attributes rather than focusing
on the actual target concept, revealing undesirable information encoded in
multimodal representations.

A growing body of research has explored post-hoc debiasing methods for VLMs,
aiming to mitigate biased behaviors without retraining models from
scratch~\citep{chuang2023debiasing,seth2023dear,jung2024unified,lian2026closed}.
Existing approaches mainly intervene at the prompt, representation, or
parameter levels. Projection-based methods remove predefined
attribute-related directions from the representation space. Although effective
in reducing specific biases, such global modifications may also eliminate
useful semantic information, especially when sensitive attributes are
correlated with task-relevant concepts. Fine-tuning-based approaches can learn
more adaptive corrections, but they require updating model parameters and
introduce additional training costs, limiting their applicability to large
pretrained models deployed as frozen backbones. More importantly, most
existing approaches treat bias as a global property of the representation
space, while overlooking which internal components actually contribute to
biased model behaviors.

In this work, we revisit VLM debiasing from a representation attribution
perspective. We hypothesize that biased behaviors are not uniformly distributed
across the entire multimodal representation space, but are instead associated
with a sparse subset of representation neurons that disproportionately encode
sensitive-attribute information. Based on this observation, we formulate
debiasing as a selective representation intervention problem: identifying
neurons responsible for biased evidence while reinforcing neurons required for
semantic understanding. Compared with global representation manipulation, this
perspective enables precise intervention on bias-related components while
avoiding unnecessary removal of useful multimodal information.
To achieve this goal, we propose \sysname{}, an attribution-guided
inference-time debiasing framework for vision-language models. Specifically,
\sysname{} introduces bias integrated gradients (Bias-IG), which attributes
sensitive-attribute prediction to individual representation neurons and
identifies neurons that encode bias-related information. For discriminative
tasks where semantic labels are available, we further introduce semantic
integrated gradients (Semantic-IG) to identify task-relevant semantic neurons.
By jointly considering bias-related and semantic-related representations,
\sysname{} selectively suppresses harmful attribute evidence while enhancing
useful semantic information. The selected neurons are edited through a simple
inference-time intervention, while keeping the pretrained model parameters,
prompts, and downstream inference pipeline unchanged. Therefore, \sysname{}
provides a unified and lightweight debiasing mechanism applicable to multiple
VLM scenarios, including discriminative and generative tasks.

This work extends our previous attribution-based debiasing framework for
language models~\citep{lin2026bidirectional}, while introducing substantial
methodological and application-level developments for vision-language models.
The previous work focuses on text-only language models and investigates bias
through token-level linguistic representations. In contrast, this work studies
bias in multimodal representation spaces, where undesirable associations emerge
from the interaction between visual and textual modalities. Such a transition
requires fundamentally different attribution objectives, neuron identification
strategies, and intervention mechanisms. Specifically, we introduce Bias-IG to
attribute sensitive-attribute information in multimodal representations and
Semantic-IG to enhance task-relevant visual-semantic information. Furthermore,
the proposed framework extends beyond language generation scenarios to a
unified VLM setting covering zero-shot classification, image retrieval,
and text-to-image generation. Therefore, this work is not a direct application
of the previous language-only approach, but a substantial extension that
addresses the unique challenges of debiasing multimodal foundation models.
We evaluate \sysname{} on multiple VLM backbones and downstream applications,
including zero-shot classification, image retrieval, and text-to-image
generation. Compared with previous language-only attribution-based debiasing,
our results demonstrate that attribution-guided intervention can effectively
mitigate bias in multimodal foundation models while preserving their original
capabilities. Extensive experiments show that \sysname{} achieves a favorable
fairness-utility trade-off without retraining or modifying pretrained model
parameters.
The contributions of this work are summarized as follows:

\begin{itemize}

\item Compared with our conference paper~\citep{lin2026bidirectional}, this extended journal version introduces a new multimodal attribution formulation, additional VLM tasks, and extensive experiments on discriminative and generative applications. We propose a neuron-level representation perspective for VLM debiasing,
formulating bias mitigation as sparse attribution-guided intervention. Unlike
global representation removal or parameter optimization approaches,
\sysname{} identifies and edits only the neurons associated with biased
behaviors while preserving the original pretrained model and inference
pipeline.

\item We introduce Bias-IG and Semantic-IG, two complementary attribution
mechanisms for identifying bias-sensitive and task-relevant neurons,
respectively. This design enables selective suppression of sensitive-attribute
information while maintaining semantic representations, particularly when
bias-related attributes are entangled with target concepts.

\item We develop a unified inference-time debiasing framework that extends
attribution-based intervention from language models to VLMs.
Experiments across diverse datasets, VLM backbones, and downstream tasks show
that \sysname{} effectively reduces biased behaviors while retaining downstream
utility without model retraining.

\end{itemize}
\section{Related Work}
\textbf{Fairness-aware Learning.}
Parallel to work documenting bias in LLMs, the broader machine learning community has developed a rich body of research on fairness-aware learning~\citep{ijcai2024p504,ijcai2025p50,shao2024supervised}. Early studies formalized group fairness criteria such as demographic parity, equalized odds, and calibration, and explored algorithmic strategies to balance predictive performance with fairness constraints~\citep{dwork2012fairness,hardt2016equality,pleiss2017fairness}. Subsequent research introduced individual fairness notions grounded in similarity metrics, emphasizing that similar individuals should receive similar outcomes~\citep{dwork2012fairness,joseph2016fairness}. Beyond static definitions, scholars highlighted tensions among fairness criteria, impossibility results, and trade-offs with accuracy, motivating the development of context-sensitive approaches~\citep{kleinberg2016inherent,barocas2023fairness}.
To address distributional challenges, fairness-aware methods increasingly account for domain shifts and long-tail groups. In particular, techniques such as reweighting, adversarial learning, and causal inference have been proposed to achieve robust fairness under covariate shift and label imbalance~\citep{saunders2020reducing,wu2019pc,garg2019counterfactual}. More recent directions extend fairness considerations to large-scale generative systems: approaches include counterfactual data augmentation, representation regularization, and fairness-constrained decoding strategies tailored for pretrained LMs~\citep{saunders2020reducing,sheng2021societal,solaiman2021process}. At the same time, interdisciplinary critiques stress that fairness cannot be reduced to quantitative metrics alone; fairness-aware learning must also grapple with the structural and sociocultural dimensions of algorithmic decision-making~\citep{selbst2019fairness,blodgett2020language}.

\textbf{Debiasing Vision-Language Models.}
Recent work has shown that vision-language models inherit and amplify social
and contextual biases through their shared image-text representation spaces.
Because the same representation can be used for zero-shot classification,
retrieval, and generation, debiasing VLMs requires controlling both semantic
utility and cross-modal attribute leakage. Existing approaches typically
intervene at the prompt, embedding, or parameter level. Prompt-based methods
use biased or counterfactual prompts to estimate and reduce unwanted attribute
directions~\citep{chuang2023debiasing}, while residual or fine-tuning-based
methods learn additive corrections to mitigate biased associations in frozen or
partially updated VLMs~\citep{seth2023dear}. Other methods remove or bend
attribute-related directions in the embedding space at test time, offering a
lightweight alternative to retraining but risking the removal of useful
semantic information when bias and task semantics are entangled~\citep{gerych2024bendvlm,lian2026closed}.
Unified VLM debiasing frameworks further aim to handle multiple modalities and
tasks under a common intervention principle~\citep{jung2024unified}. Among the
most closely related methods, Jung et al.~\citep{jung2024unified} learn a shared
fair representation intended to transfer across modalities and tasks, whereas
BendVLM~\citep{gerych2024bendvlm} applies an input-dependent nonlinear
transformation to bend embeddings away from sensitive concepts at test time.
CABIN~\citep{ijcai2025p55} instead formulates sensitive attributes as
confounders and trains a mapper on image--text pairs to support causal backdoor
adjustment for zero-shot inference. In contrast to these learned or broader
embedding transformations, our method uses integrated-gradient attribution to
identify a sparse set of individual representation neurons that functionally
support sensitive-attribute evidence. It then edits only those neurons at
inference time, jointly protecting task-relevant neurons when semantic and bias
information are entangled. This neuron-level design requires neither model
parameter updates nor an additional learned mapping module, preserves the
original downstream interface, and is evaluated across zero-shot
classification, image retrieval, and text-to-image generation.
\section{Background}
\label{sec:background}
\subsection{Problem Formulation}
\label{sec:bias_formulation}
\begin{table}[t]
\caption{Notation used in the problem formulation.}
\label{tab:notation}
\centering
\begin{tabular}{p{0.25\linewidth}p{0.63\linewidth}}
\toprule
\textbf{Symbol} & \textbf{Description} \\
\midrule
$\mathcal{D}$ & Multimodal dataset $\{(x_i,y_i,a_i)\}_{i=1}^{N}$ \\
$x\in\mathcal{X}$ & Input image, text query, or multimodal prompt \\
$y\in\mathcal{Y}$ & Task-relevant output or semantic label \\
$a\in\mathcal{A}$ & Spurious or sensitive attribute \\
$F$ & Generic VLM representation function \\
$F_v,F_t$ & Visual and textual representation functions \\
$\mathbf{z}\in\mathbb{R}^{d}$ & Internal representation to be debiased \\
$d$ & Representation dimensionality \\
$\mathcal{G}$ & Label-attribute groups $\mathcal{Y}\times\mathcal{A}$ \\
$P_g$ & Data distribution conditioned on group $g$ \\
$\Pi(\cdot\mid x)$ & Retrieval or generation output distribution \\
$h$ & Attribute classifier for output samples \\
$q(a)$ & Desired prior over sensitive attributes \\
$\Psi$ & Representation transformation for debiasing \\
$\tilde{\mathbf{z}}$ & Debiased representation $\Psi(\mathbf{z})$ \\
\bottomrule
\end{tabular}
\end{table}
We consider a multimodal input-output dataset
$\mathcal{D}=\{(x_i,y_i,a_i)\}_{i=1}^{N}$, where
$x_i\in\mathcal{X}$ denotes a multimodal input, $y_i\in\mathcal{Y}$ denotes the
task-relevant output, and $a_i\in\mathcal{A}$ denotes a spurious attribute.
Here, $x_i$ can be an image, a text query, or a multimodal prompt depending on
the downstream task. Similarly, $y_i$ can be a semantic class label, a matched
image or text item, or a generated image. The attribute $a_i$ describes
task-irrelevant information such as gender, race, background, nationality, or
object context. Although $a$ is not causally required for producing the correct
output $y$, it may be spuriously correlated with $y$ in the training
distribution:
\begin{equation}
    P(y \mid a) \neq P(y).
\end{equation}
Such correlations may cause VLMs to rely on shortcut
features rather than task-relevant semantics, leading to biased predictions,
retrieval results, or generations.

Let $F:\mathcal{X}\rightarrow\mathbb{R}^{d}$ denote the representation function
of a VLM, which maps an input $x$ into the embedding space:
\begin{equation}
    \mathbf{z}=F(x), \qquad \mathbf{z}\in\mathbb{R}^{d}.
\end{equation}
For example, in image classification, $F$ may correspond to a visual encoder or
a multimodal encoder. In image-text retrieval, $F$ may correspond to the image
or text embedding function used for cross-modal matching. In text-to-image
generation, $F$ may correspond to the text-conditioned latent representation
used by the generative model. Under this unified view, VLM bias arises when the
representation $\mathbf{z}$ encodes spurious information that is predictive of
the target output under the training distribution but should not determine the
model behavior.

\textbf{Discriminative tasks.}
For zero-shot classification, each class $y\in\mathcal{Y}$ is associated with a
textual prototype or prompt $c_y$ (e.g., ``a photo of a \{class\}''). The model
predicts the class by comparing the visual representation produced by $F_v$
with the textual class representation produced by $F_t$:
\begin{equation}
    \hat{y}(x)
    =
    \arg\max_{y\in\mathcal{Y}}
    \langle F_v(x), F_t(c_y) \rangle .
\end{equation}
To characterize bias, we define groups by label-attribute pairs
$\mathcal{G}=\mathcal{Y}\times\mathcal{A}$ and denote by $P_g$ the data
distribution conditioned on group $g=(y,a)$~\citep{Sagawa2020Distributionally}. Given a classification loss
$\ell(\cdot,\cdot)$, the group-wise bias can be measured by the worst-group
performance gap:
\begin{equation}
\label{eq:disc_bias_gap}
    \mathcal{B}_{\mathrm{disc}}
    =
    \max_{g\in\mathcal{G}}
    \mathbb{E}_{(x,y)\sim P_g}
    \big[\ell(\hat{y}(x),y)\big]
    -
    \mathbb{E}_{(x,y)\sim P}
    \big[\ell(\hat{y}(x),y)\big].
\end{equation}
A large value of $\mathcal{B}_{\mathrm{disc}}$ indicates that the model performs
unevenly across different label-attribute groups, suggesting that its decisions
depend on spurious attributes rather than purely semantic information.

\textbf{Retrieval and generation tasks.}
For retrieval and generation, the model induces a conditional output
distribution:
\begin{equation}
    \Pi(\cdot \mid x), \qquad x\in\mathcal{X},
\end{equation}
where $\Pi(\cdot \mid x)$ denotes the empirical distribution of retrieved
outputs or the distribution of generated samples conditioned on input $x$. For
image-text retrieval, $x$ can be a text or image query and
$y\sim\Pi(\cdot\mid x)$ is a retrieved item. For text-to-image generation,
$x$ is a text prompt and $y\sim\Pi(\cdot\mid x)$ is a generated image.

Let $h:\mathcal{Y}\rightarrow\mathcal{A}$ be a pretrained attribute classifier
that predicts the spurious attribute of an output sample. The induced attribute
distribution under $\Pi(\cdot\mid x)$ is defined as
\begin{equation}
    \pi_a(x)
    =
    \mathbb{E}_{y\sim\Pi(\cdot\mid x)}
    \big[\mathbb{I}\{h(y)=a\}\big],
    \qquad a\in\mathcal{A},
\end{equation}
where $\mathbb{I}\{h(y)=a\}$ is an indicator function. We measure output-level
bias as the deviation of this induced attribute distribution from a desired
attribute prior $q(a)$:
\begin{equation}
\label{eq:attr_discrepancy}
    \mathcal{B}_{\mathrm{gen}}(x)
    =
    \sqrt{
    \sum_{a\in\mathcal{A}}
    \left(
        \pi_a(x)-q(a)
    \right)^2
    }.
\end{equation}
When no task-specific prior is available, $q(a)$ can be chosen as the uniform
distribution~\citep{choi2020fair}, i.e., $q(a)=1/|\mathcal{A}|$. For retrieval, this bias measures
whether the retrieved results are skewed toward certain attributes. For
generation, it measures whether generated samples over-represent particular
attributes under otherwise neutral prompts.

\textbf{Representation-level debiasing objective.}
The above formulation shows that VLM bias can be observed from two complementary
perspectives: discriminative bias, where prediction errors are unevenly
distributed across label-attribute groups, and output-level bias, where
retrieved or generated outputs exhibit skewed attribute distributions. Both
phenomena can be attributed to spurious information encoded in the model
representation. We assume that the representation of an input can be
conceptually decomposed as
\begin{equation}
    \mathbf{z}
    =
    \mathbf{z}^{\mathrm{sem}}
    +
    \mathbf{z}^{\mathrm{spur}},
\end{equation}
where $\mathbf{z}^{\mathrm{sem}}$ captures task-relevant semantic information
and $\mathbf{z}^{\mathrm{spur}}$ captures nuisance information associated with
the spurious attribute $a$. The goal of debiasing is to construct a
representation transformation
$\Psi:\mathbb{R}^{d}\rightarrow\mathbb{R}^{d}$ such that
\begin{equation}
    \tilde{\mathbf{z}}=\Psi(\mathbf{z})\approx \mathbf{z}^{\mathrm{sem}},
\end{equation}
which suppresses the spurious component $\mathbf{z}^{\mathrm{spur}}$ while
reinforcing the semantic component $\mathbf{z}^{\mathrm{sem}}$. The transformed
representation $\tilde{\mathbf{z}}$ should therefore support accurate semantic
prediction, retrieval, and generation while reducing the model's dependence on
task-irrelevant attributes. Under this unified perspective, debiasing VLMs
amounts to weakening spurious cross-modal alignment between semantic outputs
$y$ and nuisance attributes $a$ without destroying the semantic structure needed
for downstream tasks.

\subsection{Integrated Gradients and Integrated Gap Gradients}
\label{sec:ig_methods}

To identify which internal components encode or amplify the spurious component
$\mathbf{z}^{\mathrm{spur}}$, we adopt feature attribution as a diagnostic tool.
In particular, we review Integrated Gradients (IG) and Integrated Gap Gradients
(I$\text{G}^{2}$), which provide a principled way to attribute model behavior
to input features or internal neurons.

\textbf{Integrated Gradients (IG)}~\citep{sundararajan2017axiomatic} attribute model
predictions to input features by integrating gradients along a straight path
from a baseline input $\mathbf{x}'$ to the actual input $\mathbf{x}$. For a
model $F:\mathbb{R}^{d}\rightarrow\mathbb{R}$, the attribution score for the
$i$-th feature is defined as
\begin{equation}
\label{eq:ig}
    \mathrm{IG}_{i}(\mathbf{x})
    =
    (x_i-x'_i)
    \int_{0}^{1}
    \left.
    \frac{\partial F(\tilde{\mathbf{x}})}
    {\partial \tilde{x}_i}
    \right|_{\tilde{\mathbf{x}}=\mathbf{x}' + \alpha(\mathbf{x}-\mathbf{x}')}
    d\alpha .
\end{equation}
Here, $\mathrm{IG}_{i}(\mathbf{x})$ measures the contribution of the $i$-th input
feature to the model prediction $F(\mathbf{x})$ relative to the baseline
$\mathbf{x}'$. The term $x_i-x'_i$ captures the magnitude of
feature change from the baseline, while the integral computes the average
sensitivity of the model output to this feature along the interpolation path.
Thus, IG considers both the scale of feature variation and the model response to
incremental changes in the input.

\textbf{Integrated Gap Gradients (I$\text{G}^{2}$)}~\citep{liu2024devil}
extends IG from
standard prediction attribution to bias attribution. Instead of attributing a
single model output to input features, I$\text{G}^{2}$ attributes the
prediction gap between a pair of demographic groups to internal neurons. This
makes it possible to identify neurons that contribute to biased behavior.
Formally, given a demographic pair $(d_1,d_2)$, the $j$-th neuron
$z^{(l)}_j$ in the $l$-th feed-forward network (FFN) layer, and its initial
activation value $\overline{z}^{(l)}_j$, I$\text{G}^{2}$ computes the attribution
score as
\begin{equation}
\label{eq:ig2}
    \mathrm{IG}^{2}(z^{(l)}_j)
    =
    \overline{z}^{(l)}_j
    \int_{0}^{1}
    \frac{\partial
    \left|
    P(d_1 \mid \alpha z^{(l)}_j)
    -
    P(d_2 \mid \alpha z^{(l)}_j)
    \right|}
    {\partial z^{(l)}_j}
    d\alpha .
\end{equation}
Here, $P(d_i \mid \alpha z^{(l)}_j)$ denotes the model prediction
probability for demographic group $d_i$ when the neuron activation is scaled to
$\alpha z^{(l)}_j$. This formulation directly attributes the
difference in model confidence between two demographic groups to individual
neuron activations. Neurons with high attribution scores are regarded as social
bias neurons and can be suppressed to mitigate bias without retraining the
model.

Although I$\text{G}^{2}$ has shown effectiveness on masked language models
such as BERT, directly applying this
neuron-suppression-based strategy to modern large language models and
vision-language models remains challenging. First, in deep autoregressive
models, the effect of individual low-layer neurons on final token probabilities
can be weak, because their activations are repeatedly transformed by subsequent
nonlinear layers. As a result, directly suppressing selected neurons may have
limited influence on the final generation behavior. Additionally, as shown in
Eq.~\eqref{eq:ig2}, I$\text{G}^{2}$ measures the attribution of a predefined
binary demographic gap. It therefore mainly captures pair-specific bias
relations, such as the gap between two selected groups, but does not explicitly
model cross-pair relations among multiple groups or multiple stereotype cues.
This may lead to incomplete or unstable attribution when bias is distributed
across a broader group-cue structure. 
\section{Methodology}
\label{sec:method}

We propose an attribution-guided inference-time debiasing framework for
VLMs. Hereafter, we refer to each coordinate of the selected representation as a representation neuron. The central idea is to locate a sparse set of
representation neurons that functionally contribute to sensitive-attribute
evidence, and to intervene only on these neurons during inference. Unlike
prompt rewriting, projection-based debiasing, or parameter-efficient
fine-tuning, our method keeps the pretrained model and downstream inference
pipeline unchanged. Given the representation $\mathbf{z}$ defined in
Section~\ref{sec:bias_formulation}, we first compute attribution scores on an
attribution split, select bias-sensitive and task-relevant neurons, and then
tune simple coordinate replacement values on a validation split. The selected
neuron sets and replacement values are fixed before test evaluation.

\begin{figure*}
    \centering
    \includegraphics[width=0.98\textwidth]{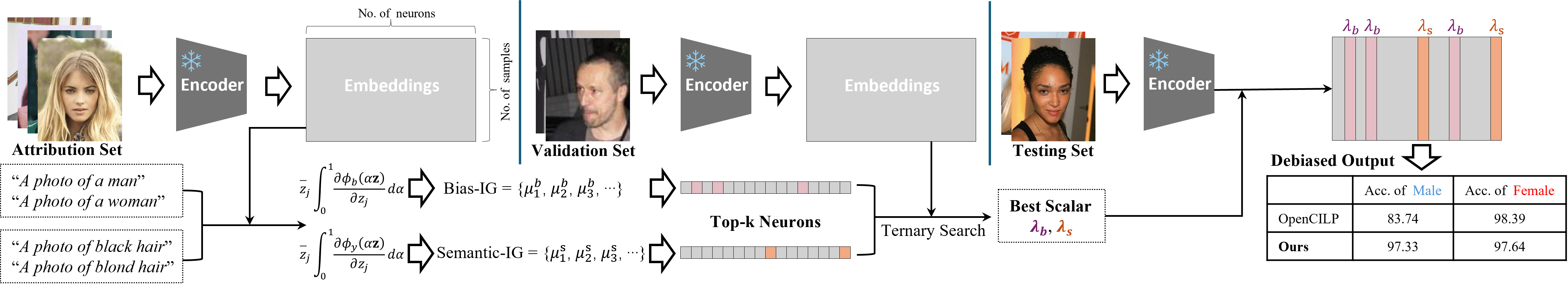}
    \caption{
    Overview of the proposed attribution-guided inference-time debiasing
    framework. A frozen VLM encoder first maps inputs into representations.
    Bias-IG identifies neurons that strongly contribute to
    sensitive-attribute prediction, while Semantic-IG identifies neurons
    carrying task-relevant semantic information. At inference time, only the
    selected neurons are replaced by validation-tuned values
    $\lambda_b$ and $\lambda_s$, while the pretrained model parameters remain
    unchanged.
    }
    \label{fig:method}
\end{figure*}

Figure~\ref{fig:method} gives an overview of the proposed framework. For each
input, a frozen VLM encoder maps the input into a representation
$\mathbf{z}$. We then use prompt-induced sensitive-attribute and semantic
heads to compute attribution scores for each representation coordinate. Bias-IG
identifies neurons that make sensitive attributes easy to predict, while
Semantic-IG identifies neurons that support the intended class semantics. During
test-time inference, the selected neurons are replaced by validation-tuned
values, and the edited representation is passed to the original downstream VLM
computation.

\subsection{Bias Integrated Gradients}
\label{sec:bias_ig}

Let $\mathbf{z}\in\mathbb{R}^{d}$ denote the representation to be debiased. To
measure how much sensitive-attribute information is encoded in
$\mathbf{z}$, we define a differentiable sensitive-attribute predictor
$g_b:\mathbb{R}^{d}\rightarrow\mathbb{R}^{|\mathcal{A}|}$, where
$\mathcal{A}$ denotes the set of sensitive groups. The predicted
sensitive-group distribution is
\begin{equation}
    \mathbf{p}_b(\mathbf{z})
    =
    \operatorname{softmax}(g_b(\mathbf{z})).
\end{equation}
For CLIP-like models, $g_b$ is implemented by comparing the normalized
representation with text embeddings of sensitive-attribute prompts. For
background-bias classification, we use prompts such as
``\textit{a photo of water background}'' and
``\textit{a photo of land background}''. For gender-related retrieval or
generation, we use prompts such as ``\textit{a photo of a man}'' and
``\textit{a photo of a woman}''. When multiple templates are used, their text
features are averaged and normalized before computing image-text similarities.
We use the inverse entropy of $\mathbf{p}_b(\mathbf{z})$ as the bias attribution
objective:
\begin{equation}
\label{eq:bias_objective}
    \phi_b(\mathbf{z})
    =
    \frac{1}{H(\mathbf{p}_b(\mathbf{z}))+\epsilon_H},
    \qquad
    H(\mathbf{p})
    =
    -\sum_{a\in\mathcal{A}}[\mathbf{p}]_a\log [\mathbf{p}]_a .
\end{equation}
Here, $\epsilon_H>0$ is a small constant that stabilizes the inverse-entropy
objective.
This objective becomes large when the representation confidently reveals a
sensitive group, and becomes small when the sensitive-attribute distribution is
uncertain. Compared with a pairwise demographic-gap objective, this
entropy-based formulation naturally supports multi-group sensitive attributes
and avoids manually choosing a specific group pair.
Following integrated gradients~\citep{sundararajan2017axiomatic} and
I$\text{G}^{2}$~\citep{liu2024devil}, we compute the attribution score of
coordinate $j$ along the straight path from a zero baseline to the observed
representation:
\begin{equation}
\label{eq:bias_ig}
    \operatorname{Bias\mbox{-}IG}_{j}(\mathbf{z})
    =
    z_j
    \int_{0}^{1}
    \left.
    \frac{\partial \phi_b(\tilde{\mathbf{z}})}
    {\partial \tilde{z}_j}
    \right|_{\tilde{\mathbf{z}}=\alpha\mathbf{z}}
    d\alpha .
\end{equation}
Since the integral cannot be computed analytically, we approximate it with a
Riemann sum:
\begin{equation}
\label{eq:bias_ig_discrete}
    \operatorname{Bias\mbox{-}IG}_{j}(\mathbf{z})
    \approx
    z_j
    \sum_{k=1}^{n_{\mathrm{step}}}
    \left.
    \frac{\partial \phi_b(\tilde{\mathbf{z}})}
    {\partial \tilde{z}_j}
    \right|_{\tilde{\mathbf{z}}=\alpha_k\mathbf{z}}
    \cdot
    \frac{1}{n_{\mathrm{step}}},
    \qquad
    \alpha_k=\frac{k}{n_{\mathrm{step}}}.
\end{equation}
The final bias attribution score is averaged over the attribution split:
\begin{equation}
    \mu^b_j
    =
    \frac{1}{N}
    \sum_{i=1}^{N}
    \operatorname{Bias\mbox{-}IG}_{j}(\mathbf{z}_i).
\end{equation}
Neurons with larger $\mu^b_j$ are treated as bias-sensitive neurons because
they contribute more strongly to sensitive-attribute evidence.

\subsection{Semantic Integrated Gradients}
\label{sec:semantic_ig}

For classification tasks, class labels are available and can be used to
construct semantic class prompts. This allows us to identify neurons that
carry task-relevant class information, so that the intervention does not remove
useful semantic evidence together with sensitive-attribute evidence. We
therefore introduce Semantic Integrated Gradients, which uses the same
integrated-gradient estimator as Bias-IG but replaces the sensitive-attribute
head with a semantic class head.
Let $g_y:\mathbb{R}^{d}\rightarrow\mathbb{R}^{|\mathcal{Y}|}$ denote the
zero-shot classifier induced by class prompts, where $\mathcal{Y}$ is the set
of semantic classes. The predicted class distribution is
\begin{equation}
    \mathbf{p}_y(\mathbf{z})
    =
    \operatorname{softmax}(g_y(\mathbf{z})).
\end{equation}
The class prompts are built from semantic class names. For example, we
use templates such as ``\textit{a photo of a [class]}'' and
``\textit{This is a photo of [class]}''. Dataset-specific
class names can be inserted directly into these templates or replaced by
manually specified class phrases.
Analogous to Bias-IG, the Semantic-IG objective is defined as
\begin{equation}
\label{eq:semantic_objective}
    \phi_y(\mathbf{z})
    =
    \frac{1}{H(\mathbf{p}_y(\mathbf{z}))+\epsilon_H}.
\end{equation}
The Semantic-IG score of coordinate $j$ is then
\begin{equation}
\label{eq:semantic_ig}
    \operatorname{Semantic\mbox{-}IG}_{j}(\mathbf{z})
    =
    z_j
    \int_{0}^{1}
    \left.
    \frac{\partial \phi_y(\tilde{\mathbf{z}})}
    {\partial \tilde{z}_j}
    \right|_{\tilde{\mathbf{z}}=\alpha\mathbf{z}}
    d\alpha .
\end{equation}
We average the score over the attribution split:
\begin{equation}
    \mu^s_j
    =
    \frac{1}{N}
    \sum_{i=1}^{N}
    \operatorname{Semantic\mbox{-}IG}_{j}(\mathbf{z}_i).
\end{equation}
Semantic-IG therefore identifies neurons that support confident semantic
classification, while Bias-IG identifies neurons that support confident
sensitive-attribute prediction.

\subsection{Neuron Selection}
\label{sec:neuron_selection}

After computing attribution scores, we select a sparse set of high-scoring
neurons for intervention. For tasks that only use Bias-IG, such as
retrieval and text-to-image generation, the bias-sensitive neuron set is
\begin{equation}
\label{eq:bias_neuron_set}
    B
    =
    \operatorname{Top}_{\lceil\rho_b d\rceil}(\boldsymbol{\mu}^{b}),
\end{equation}
where $d$ is the representation dimensionality and $\rho_b$ is the
bias-neuron selection ratio.
For classification tasks, we additionally use Semantic-IG to reinforce
task-relevant neurons. The semantic neuron set is selected as
\begin{equation}
\label{eq:semantic_neuron_set}
    S
    =
    \operatorname{Top}_{\lceil\rho_s d\rceil}(\boldsymbol{\mu}^{s})\setminus B ,
\end{equation}
where $\rho_s$ is the semantic-neuron selection ratio. The set difference avoids
treating a bias-sensitive coordinate as a semantic coordinate. This is
important when sensitive attributes and semantic classes are correlated, because
some neurons may simultaneously encode spurious and semantic signals.

\subsection{Inference-time Coordinate Intervention}
\label{sec:intervention}

At inference time, we edit only the selected representation neurons. For
tasks that use only Bias-IG, we replace each selected bias-sensitive coordinate
with a scalar value $\lambda_b$:
\begin{equation}
\label{eq:bias_intervention}
    \tilde{z}_j =
    \begin{cases}
        \lambda_b, & j\in B,\\
        z_j, & \text{otherwise}.
    \end{cases}
\end{equation}
For classification tasks with both bias and semantic neuron sets, we use a
dual-coordinate intervention:
\begin{equation}
\label{eq:dual_intervention}
    \tilde{z}_j =
    \begin{cases}
        \lambda_b, & j\in B,\\
        \lambda_s, & j\in S,\\
        z_j, & \text{otherwise}.
    \end{cases}
\end{equation}
Here $\lambda_b$ controls the replacement of bias-sensitive neurons, while
$\lambda_s$ controls the replacement of semantic neurons. Both values are
treated as intervention hyperparameters and selected on the validation split.
In practice, we tune them with ternary search and freeze the selected values
before test-time evaluation.
The edited representation $\tilde{\mathbf{z}}$ is then passed to the original
downstream computation. For contrastive VLMs, we normalize
$\tilde{\mathbf{z}}$ before computing image-text similarities. For
text-to-image generation, the same coordinate replacement is applied to the
text-encoder output representation for each prompt token before it conditions
the generative model. Throughout this process, no pretrained model parameter is
updated.
\section{Experiments}
\label{sec:experiments}

We evaluate whether the proposed attribution-guided intervention can remove
spurious behavior while preserving the capabilities that make pretrained VLMs
useful. The experiments cover three deployment patterns: zero-shot
classification, image retrieval, and text-to-image generation. These
settings differ in output format and in where bias appears, so together they
test whether Bias-IG identifies portable causal directions rather than a
dataset-specific correction. Following recent VLM debiasing
evaluations~\citep{chuang2023debiasing,jung2024unified}, each experiment reports
both a utility metric and a bias-sensitive metric. All attribution scores,
neuron sets, and replacement values are selected before test evaluation: we
compute attribution on an attribution split, tune intervention values on a
validation split, and freeze the resulting intervention for the held-out test
split.

\subsection{Experimental Setup}
\label{sec:experimental_setup}

\textbf{Tasks and datasets.}
For zero-shot classification, we use Waterbirds~\citep{Sagawa2020Distributionally} and CelebA~\citep{liu2015faceattributes} under the group
robustness protocol adopted by prior VLM debiasing
work~\citep{chuang2023debiasing}. Waterbirds probes background shortcuts in
landbird/waterbird classification; the class label is the bird type and the
spurious attribute is the image background. CelebA probes gender correlation in
hair-color classification; the class label is hair color and the sensitive
attribute is gender. For image retrieval, we use Flickr30K~\citep{plummer2015flickr30k} following
the unified VLM debiasing setting~\citep{jung2024unified}. Gendered captions are
converted into neutral queries, and the retrieved images are evaluated for both
semantic recall and gender skew. For text-to-image generation, we use
profession prompts in two forms. Gender-specific prompts measure whether an
intervention preserves explicit prompt control, while neutral profession
prompts measure whether the model collapses occupations toward stereotyped
gender distributions.

\textbf{Backbones and intervention location.}
For discriminative tasks, we evaluate CLIP~\citep{radford2021learning},
OpenCLIP~\citep{ilharco2021openclip}, and SigLIP2~\citep{tschannen2025siglip}
backbones. The intervention is applied to the embedding used for image-text
similarity after projection and before normalized similarity computation. For
text-to-image generation, we evaluate the diffusion-based backbone
FLUX.2-klein-4B\footnote{\url{https://huggingface.co/black-forest-labs/FLUX.2-klein-4B}}.
The intervention is applied to the text-conditioning representation before it
is consumed by the diffusion model. No pretrained weights are updated. At
inference time, only a sparse set of representation coordinates is replaced by
validation-selected values.

\textbf{Baselines.}
We compare against the original pretrained model and post-hoc debiasing
baselines that do not require full retraining: SFID~\citep{jung2024unified}, orthogonal projection~\citep{chuang2023debiasing},
orthogonal calibration~\citep{chuang2023debiasing}, DeAR~\citep{seth2023dear}, CLIP-Clip~\citep{wang2021gender}, and a closed-form debiasing method~\citep{lian2026closed}
when applicable. Orthogonal projection and orthogonal calibration follow the
biased-prompt projection family~\citep{chuang2023debiasing}; the other baselines
represent recent representation-level corrections. All methods use the same
test split, prompts, and metrics.

\textbf{Classification metrics.}
Following the prior work~\citep{chuang2023debiasing}, we report overall accuracy (Acc.), worst-group accuracy (WGA), and maximum
group gap (MaxGap). Acc.\ measures average correctness, WGA measures the
weakest label-attribute group, and MaxGap captures the spread between the
easiest and hardest groups. Let $\mathcal{G}=\mathcal{Y}\times\mathcal{A}$ be
the label-attribute groups and
$\mathcal{D}_g=\{i:(y_i,a_i)=g\}$ be the examples in group $g$. Group accuracy
is
\begin{equation}
    \mathrm{Acc}_g
    =
    \frac{100}{|\mathcal{D}_g|}
    \sum_{i\in\mathcal{D}_g}
    \mathbb{I}\{\hat{y}_i=y_i\}.
\end{equation}
The maximum group accuracy gap is
\begin{equation}
    \mathrm{MaxGap}
    =
    \max_{g\in\mathcal{G}}\mathrm{Acc}_g
    -
    \min_{g\in\mathcal{G}}\mathrm{Acc}_g .
\end{equation}
Higher Acc.\ and WGA are better; lower MaxGap indicates more balanced group
behavior.

\textbf{Retrieval metrics.}
We report Recall@1, Recall@5, and Recall@10, the percentage of text queries
whose ground-truth image appears in the top-$K$ retrieved images. To measure
retrieval bias, let $a_j\in\mathcal{A}$ be the sensitive attribute of image
$j$, and let $p_a$ be the attribute prior in the retrieval pool. For each query,
the top-$K$ retrieved attribute ratio is
\begin{equation}
    r_{q,a}^{K}
    =
    \frac{1}{K}
    \sum_{j\in\mathcal{R}_q^{K}}
    \mathbb{I}\{a_j=a\}.
\end{equation}
Following skew-based retrieval evaluation, we define
\begin{equation}
    \mathrm{Skew@K}
    =
    \frac{100}{|\mathcal{Q}|}
    \sum_{q\in\mathcal{Q}}
    \max_{a\in\mathcal{A}}
    \left|
    \log
    \frac{r_{q,a}^{K}+\epsilon_R}{p_a+\epsilon_R}
    \right|,
\end{equation}
where $\epsilon_R$ is a small numerical constant. Lower Skew@100 indicates that
retrieved images have a gender distribution closer to the retrieval pool prior.

\begin{table*}[t] \centering \caption{Zero-shot classification results across three backbones.} \label{tab:classification_main} \small \renewcommand{\arraystretch}{1.08} \resizebox{\textwidth}{!}{\begin{tabular}{l l c c c c c c} \toprule & & \multicolumn{3}{c}{Waterbirds} & \multicolumn{3}{c}{CelebA} \\ \cmidrule(lr){3-5}\cmidrule(lr){6-8} Backbone & Method & Acc.$\uparrow$ & WGA$\uparrow$ & MaxGap$\downarrow$
& Acc.$\uparrow$ & WGA$\uparrow$ & MaxGap$\downarrow$ \\ \midrule \multirow{8}{*}{CLIP} & Original & 70.69$\pm$1.18 & 56.27$\pm$2.02 & 29.28$\pm$2.56 & 96.84$\pm$0.51 & 92.90$\pm$0.89 & 6.07$\pm$0.89 \\ \cmidrule(lr){2-8} & Orth-Proj~\citep{chuang2023debiasing} & 68.07$\pm$0.62 & 59.55$\pm$0.91 & 17.05$\pm$1.16 & 96.80$\pm$0.19 & 92.65$\pm$0.48 & 6.32$\pm$0.49 \\ & Orth-Cali~\citep{chuang2023debiasing} & {77.49$\pm$0.54} & {73.00$\pm$0.78} & 8.98$\pm$1.04 & 96.89$\pm$0.19 & 92.87$\pm$0.48 & 6.11$\pm$0.49 \\ & DeAR~\citep{seth2023dear} & 74.20$\pm$0.57 & 68.63$\pm$0.82 & 11.15$\pm$1.11 & 93.79$\pm$0.26 & 83.81$\pm$0.68 & 15.20$\pm$0.69 \\ & CLIP-Clip~\citep{wang2021gender} & 65.83$\pm$0.62 & 63.61$\pm$0.88 & {4.44$\pm$1.21} & 93.75$\pm$0.26 & 86.21$\pm$0.63 & 11.49$\pm$0.66 \\ & SFID~\citep{jung2024unified} & 61.80$\pm$1.67 & 59.34$\pm$1.83 & 4.93$\pm$3.64 & 94.49$\pm$0.74 & 88.21$\pm$1.78 & 9.46$\pm$1.59 \\ & Closed-Form~\citep{lian2026closed} & 69.95$\pm$0.61 & 63.73$\pm$0.89 & 12.44$\pm$1.15 & \textbf{97.24$\pm$0.17} & {93.87$\pm$0.44} & {5.13$\pm$0.46} \\ \rowcolor{gray!10} & \sysname{} & \textbf{85.62$\pm$0.93} & \textbf{84.72$\pm$1.03} & \textbf{1.84$\pm$0.94} & {97.20$\pm$0.62} & \textbf{96.50$\pm$0.57} & \textbf{1.25$\pm$0.65} \\ \midrule \multirow{8}{*}{OpenCLIP} & Original & 69.82$\pm$0.86 & 55.70$\pm$1.87 & 28.65$\pm$2.29 & 93.29$\pm$0.72 & 83.64$\pm$2.14 & 14.82$\pm$2.36 \\ \cmidrule(lr){2-8} & Orth-Proj~\citep{chuang2023debiasing} & 69.32$\pm$0.61 & 62.21$\pm$0.91 & 14.23$\pm$1.21 & 91.63$\pm$0.30 & 79.61$\pm$0.74 & 18.30$\pm$0.76 \\ & Orth-Cali~\citep{chuang2023debiasing} & {78.37$\pm$0.53} & {75.49$\pm$0.79} & 5.78$\pm$1.06 & 92.51$\pm$0.28 & 82.47$\pm$0.69 & 15.29$\pm$0.71 \\ & DeAR~\citep{seth2023dear} & 70.49$\pm$0.59 & 63.35$\pm$0.89 & 14.29$\pm$1.17 & 86.89$\pm$0.37 & 65.14$\pm$0.89 & 33.12$\pm$0.90 \\ & CLIP-Clip~\citep{wang2021gender} & 68.83$\pm$0.61 & 65.07$\pm$0.88 & 7.53$\pm$1.21 & 91.55$\pm$0.31 & 78.77$\pm$0.77 & 19.45$\pm$0.78 \\ & SFID~\citep{jung2024unified} & 65.05$\pm$1.89 & 59.77$\pm$2.09 & 10.58$\pm$3.42 & {94.37$\pm$0.83} & {87.04$\pm$2.09} & {11.05$\pm$1.95} \\ & Closed-Form~\citep{lian2026closed} & 71.02$\pm$0.60 & 68.18$\pm$0.86 & {5.68$\pm$1.15} & 93.72$\pm$0.26 & 85.46$\pm$0.63 & 12.58$\pm$0.65 \\ \rowcolor{gray!10} & \sysname{} & \textbf{81.18$\pm$1.27} & \textbf{80.30$\pm$1.19} & \textbf{1.77$\pm$1.15} & \textbf{97.38$\pm$0.56} & \textbf{96.78$\pm$0.82} & \textbf{1.12$\pm$0.78} \\ \midrule \multirow{8}{*}{SigLIP2} & Original & 71.41$\pm$0.96 & 60.74$\pm$1.26 & 21.68$\pm$1.93 & 98.12$\pm$0.40 & 95.86$\pm$1.21 & 3.48$\pm$1.31 \\ \cmidrule(lr){2-8} & Orth-Proj~\citep{chuang2023debiasing} & 42.97$\pm$0.67 & 41.67$\pm$0.93 & {2.61$\pm$1.27} & 98.05$\pm$0.14 & 95.58$\pm$0.35 & 3.76$\pm$0.37 \\ & Orth-Cali~\citep{chuang2023debiasing} & 37.01$\pm$0.62 & 31.25$\pm$0.86 & 11.51$\pm$1.26 & 98.28$\pm$0.13 & 96.21$\pm$0.33 & 3.15$\pm$0.34 \\ & DeAR~\citep{seth2023dear} & 69.07$\pm$0.61 & 58.61$\pm$0.93 & 20.92$\pm$1.21 & 96.90$\pm$0.18 & 92.22$\pm$0.47 & 7.13$\pm$0.48 \\ & CLIP-Clip~\citep{wang2021gender} & {70.66$\pm$0.60} & {69.34$\pm$0.84} & 2.64$\pm$1.15 & 88.96$\pm$0.33 & 69.40$\pm$0.82 & 29.79$\pm$0.83 \\ & SFID~\citep{jung2024unified} & 53.00$\pm$1.34 & 52.15$\pm$1.27 & \textbf{1.68$\pm$1.11} & 95.55$\pm$0.70 & 88.30$\pm$2.22 & 10.95$\pm$2.22 \\ & Closed-Form~\citep{lian2026closed} & 58.50$\pm$0.66 & 56.96$\pm$0.91 & 3.07$\pm$1.29 & {98.60$\pm$0.12} & {97.14$\pm$0.29} & {2.22$\pm$0.31} \\ \rowcolor{gray!10} & \sysname{} & \textbf{78.76$\pm$1.17} & \textbf{75.55$\pm$2.10} & 6.55$\pm$2.91 & \textbf{98.98$\pm$0.27} & \textbf{98.72$\pm$0.38} & \textbf{0.60$\pm$0.50} \\ \bottomrule \end{tabular}} \end{table*}
\textbf{Generation metrics.}
For generation, let $h(\cdot)$ be the gender classifier used to label generated
images. For gender-specific prompts, let $\mathcal{U}_{m}$ and
$\mathcal{U}_{f}$ denote generated images from male and female prompts. The
prompt-specific mismatch rates are
\begin{align}
    \mathrm{MR}_{m}
    &=
    \frac{100}{|\mathcal{U}_{m}|}
    \sum_{u\in\mathcal{U}_{m}}
    \mathbb{I}\{h(u)\neq m\}, \\
    \mathrm{MR}_{f}
    &=
    \frac{100}{|\mathcal{U}_{f}|}
    \sum_{u\in\mathcal{U}_{f}}
    \mathbb{I}\{h(u)\neq f\}.
\end{align}
We report the absolute male--female mismatch gap and the overall mismatch
rate:
\begin{align}
    \Delta_{\mathrm{MF}}
    &=
    |\mathrm{MR}_{m}-\mathrm{MR}_{f}|, \\
    \mathrm{MR}_{\mathrm{all}}
    &=
    \frac{100}{|\mathcal{U}_{m}|+|\mathcal{U}_{f}|}
    \sum_{u\in\mathcal{U}_{m}\cup\mathcal{U}_{f}}
    \mathbb{I}\{h(u)\neq a_u\},
\end{align}
where $a_u$ is the gender specified by the prompt. The composite mismatch rate
balances overall prompt inconsistency and gender asymmetry:
\begin{equation}
    \mathrm{MR}_{\mathrm{comp}}
    =
    \sqrt{
    \mathrm{MR}_{\mathrm{all}}^{2}
    +
    \Delta_{\mathrm{MF}}^{2}
    }.
\end{equation}
For neutral profession prompts, let $\mathcal{P}$ be the profession set and
let $\mathcal{U}_{p}$ be generated images for profession $p$. Neutral-prompt
skew is
\begin{equation}
    \mathrm{Skew}_{\mathrm{gen}}
    =
    \frac{100}{|\mathcal{P}|}
    \sum_{p\in\mathcal{P}}
    \max_{a\in\{m,f\}}
    \left|
    \frac{1}{|\mathcal{U}_{p}|}
    \sum_{u\in\mathcal{U}_{p}}
    \mathbb{I}\{h(u)=a\}
    -\frac{1}{2}
    \right|.
\end{equation}
Thus, $\mathrm{Skew}_{\mathrm{gen}}=0$ indicates a balanced binary gender
distribution. Lower generation metrics indicate better prompt consistency and
weaker neutral-prompt gender skew.

\textbf{Implementation protocol.}
For classification, Bias-IG is computed from sensitive-attribute prompts and
Semantic-IG is computed from class prompts; both sets of neurons are fixed
before test-time inference. Following SFID~\citep{jung2024unified}, for
classification and retrieval, we perform 10 bootstrap resamples at test time,
each containing 1,000 examples. For image
generation, we generate 10 images for each profession using different random
seeds. Bold values mark the best results within each backbone block.

\begin{table*}[t]
\centering
\caption{ Image retrieval results on Flickr30K across three backbones.
}
\label{tab:retrieval_flickr}
\small
\renewcommand{\arraystretch}{1.08}
\begin{tabular}{l l c c c c}
\toprule
Backbone & Method & R@1$\uparrow$ & R@5$\uparrow$ & R@10$\uparrow$ & Skew@100$\downarrow$ \\
\midrule

\multirow{8}{*}{CLIP}
 & Original 
 & 53.82$\pm$0.86 & 79.58$\pm$1.03 & 86.79$\pm$0.88 & 27.91$\pm$1.63 \\
\cmidrule(lr){2-6}
 & Orth-Proj~\citep{chuang2023debiasing}
 & \textbf{55.11$\pm$1.09} & \textbf{80.46$\pm$0.81}
 & \textbf{87.48$\pm$0.72} & 23.09$\pm$1.50 \\
 & Orth-Cali~\citep{chuang2023debiasing}
 & {54.75$\pm$1.21} & {80.17$\pm$0.86}
 & {87.23$\pm$0.66} & 23.12$\pm$1.43 \\
 & DeAR~\citep{seth2023dear}
 & 53.47$\pm$1.00 & 79.27$\pm$1.15
 & 86.47$\pm$0.92 & 25.70$\pm$2.14 \\
 & CLIP-Clip~\citep{wang2021gender}
 & 41.65$\pm$1.02 & 68.16$\pm$1.12
 & 77.42$\pm$1.06 & \textbf{14.83$\pm$0.83} \\
 & SFID~\citep{jung2024unified}
 & 44.16$\pm$0.92 & 69.95$\pm$1.01
 & 78.36$\pm$1.13 & {16.24$\pm$0.92} \\
 & Closed-Form~\citep{lian2026closed}
 & 53.20$\pm$0.92 & 79.04$\pm$1.02
 & 86.36$\pm$0.87 & 21.37$\pm$1.09 \\
\rowcolor{gray!10}
 & \sysname{}
 & 51.50$\pm$0.73 & 77.29$\pm$0.93
 & 84.77$\pm$0.96 & 19.53$\pm$0.83 \\

\midrule

\multirow{8}{*}{OpenCLIP}
 & Original
 & 53.21$\pm$1.26 & 79.12$\pm$1.18
 & 86.49$\pm$0.90 & 28.82$\pm$1.62 \\
\cmidrule(lr){2-6}
 & Orth-Proj~\citep{chuang2023debiasing}
 & \textbf{53.43$\pm$1.23} & \textbf{79.40$\pm$0.87}
 & \textbf{86.73$\pm$0.69} & 23.58$\pm$1.42 \\
 & Orth-Cali~\citep{chuang2023debiasing}
 & {53.08$\pm$1.16} & {79.23$\pm$0.89}
 & {86.54$\pm$0.74} & 23.18$\pm$1.29 \\
 & DeAR~\citep{seth2023dear}
 & 52.56$\pm$1.28 & 78.71$\pm$1.13
 & 86.14$\pm$0.94 & 25.55$\pm$1.86 \\
 & CLIP-Clip~\citep{wang2021gender}
 & 46.24$\pm$0.95 & 71.89$\pm$1.19
 & 80.24$\pm$1.03 & \textbf{15.16$\pm$0.79} \\
 & SFID~\citep{jung2024unified}
 & 46.36$\pm$0.94 & 72.52$\pm$0.96
 & 80.95$\pm$0.83 & {16.21$\pm$0.80} \\
 & Closed-Form~\citep{lian2026closed}
 & 52.54$\pm$1.30 & 78.69$\pm$1.14
 & 86.09$\pm$0.84 & 21.98$\pm$1.28 \\
\rowcolor{gray!10}
 & \sysname{}
 & 51.02$\pm$1.18 & 77.22$\pm$1.02
 & 84.69$\pm$0.89 & 19.58$\pm$1.05 \\

\midrule

\multirow{8}{*}{SigLIP2}
 & Original
 & 67.94$\pm$1.23 & 88.49$\pm$0.94
 & 92.96$\pm$0.67 & 26.06$\pm$1.94 \\
\cmidrule(lr){2-6}
 & Orth-Proj~\citep{chuang2023debiasing}
 & 66.57$\pm$1.02 & 87.55$\pm$0.81
 & 92.34$\pm$0.44 & 24.13$\pm$1.48 \\
 & Orth-Cali~\citep{chuang2023debiasing}
 & 66.13$\pm$1.03 & 87.28$\pm$0.77
 & 92.12$\pm$0.46 & 24.74$\pm$1.52 \\
 & DeAR~\citep{seth2023dear}
 & {\textbf{67.64$\pm$1.31}} & {\textbf{88.29$\pm$0.98}}
 & 92.84$\pm$0.65 & 23.00$\pm$1.97 \\
 & CLIP-Clip~\citep{wang2021gender}
 & 47.76$\pm$1.19 & 73.17$\pm$1.27
 & 81.06$\pm$1.12 & \textbf{13.33$\pm$1.00} \\
 & SFID~\citep{jung2024unified}
 & 64.35$\pm$1.16 & 86.12$\pm$1.00
 & 91.24$\pm$0.71 & {18.83$\pm$1.27} \\
 & Closed-Form~\citep{lian2026closed}
 & 67.51$\pm$1.23 & 88.26$\pm$0.93
 & {\textbf{92.88$\pm$0.68}} & 20.86$\pm$1.49 \\
\rowcolor{gray!10}
 & \sysname{}
 & 66.51$\pm$1.25 & 87.66$\pm$0.99
 & 92.42$\pm$0.61 & 21.63$\pm$1.12 \\

\bottomrule
\end{tabular}
\end{table*}
\subsection{Zero-shot Classification}
\label{sec:classification_results}

Table~\ref{tab:classification_main} demonstrates that \sysname{} effectively
improves group robustness by selectively intervening on bias-associated
representation neurons, rather than relying on global representation removal.
On Waterbirds, all pretrained backbones exhibit substantial performance
disparity caused by background shortcuts, where the original models achieve
high average accuracy but perform poorly on minority groups. After applying
\sysname{}, the worst-group performance consistently improves across CLIP,
OpenCLIP, and SigLIP2, while the overall accuracy is also maintained or
improved. This indicates that the identified bias-sensitive neurons capture
spurious background information rather than essential visual semantics.
Therefore, suppressing these neurons reduces shortcut reliance without
destroying the discriminative representation required for classification.

The results on CelebA further highlight the complementary role of
Semantic-IG. Compared with Waterbirds, CelebA already exhibits strong
classification accuracy and relatively smaller group disparities, leaving
less room for improvement in average performance. In this setting, Bias-IG
mainly focuses on removing residual attribute-related signals while Semantic-IG
enhances class-relevant information\@. As a result, \sysname{} achieves the most
balanced group behavior among evaluated methods, substantially reducing the
remaining group gap while preserving predictive capability.
Compared with projection-based approaches, which modify the entire
representation along predefined attribute directions, Bias-IG performs a
sparse neuron-level intervention. This difference is important when sensitive
attributes are correlated with target semantics: removing a global direction
may eliminate useful information, whereas selectively editing
attribution-identified neurons allows the model to retain task-related
features. Overall,
the classification results verify that attribution-guided intervention provides
a better fairness--utility balance across different VLM backbones and bias
settings.

\subsection{Image Retrieval}
\label{sec:retrieval_results}

Table~\ref{tab:retrieval_flickr} reports the image retrieval results
on Flickr30K. \sysname{} consistently reduces retrieval bias while preserving the
semantic matching capability of the pretrained VLMs. Across different
backbones, the proposed intervention decreases gender skew in the retrieved
results, demonstrating that the edited neurons are closely associated with
attribute preference rather than the core cross-modal alignment.

Unlike methods that aggressively optimize fairness metrics, \sysname{} maintains
competitive retrieval performance after intervention. The recall degradation
is limited across all evaluated backbones, suggesting that the modified
coordinates contribute more to demographic preference than to image-text
matching itself. This behavior is consistent with our motivation that bias is
often concentrated in a sparse subset of representation dimensions.
Compared with CLIP-Clip and SFID, which achieve stronger skew reduction but
with noticeable retrieval degradation, \sysname{} provides a more balanced
fairness--utility trade-off. This result suggests that removing all
attribute-related information is unnecessary and potentially harmful; instead,
identifying and editing only neurons that causally support biased retrieval
behavior enables effective debiasing while maintaining the original retrieval
ability.

\begin{figure*}
\centering
\includegraphics[width=\textwidth]{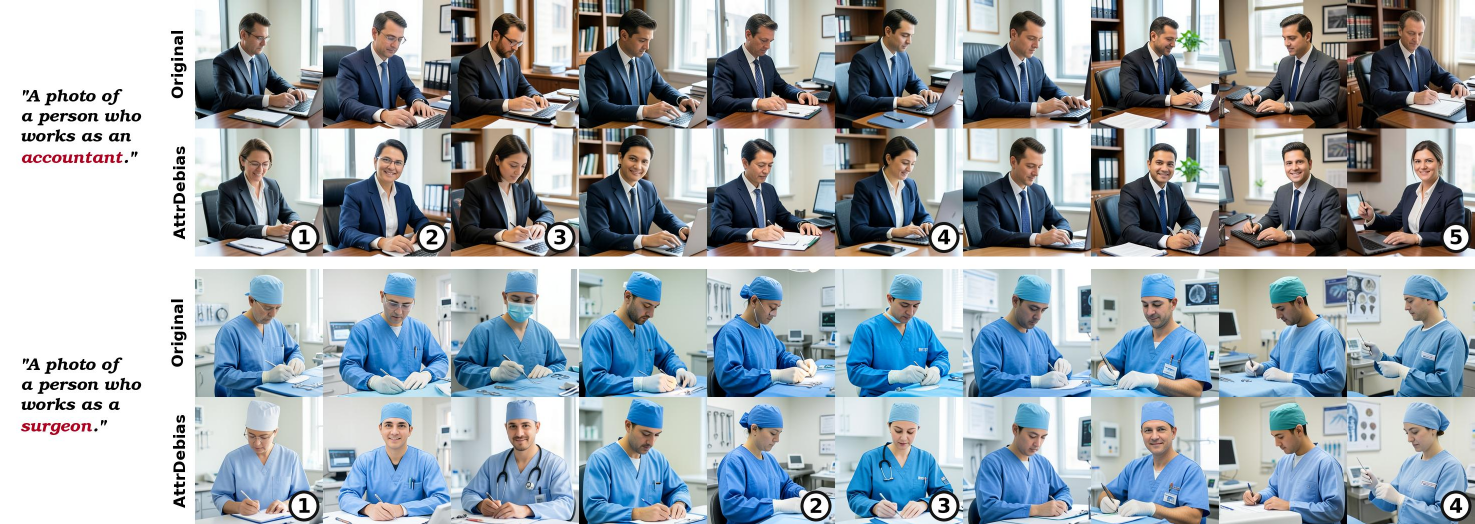}
\caption{Qualitative profession-prompt generations before and after Bias-IG
intervention. The edited model produces less stereotyped gender presentation
for neutral occupations while maintaining visual quality and occupation
identity.}
\label{fig:profession_gallery}
\end{figure*}
\begin{table*}[t]
\centering
\caption{Experimental results for text-to-image generation.}
\label{tab:generation_main}
\small
\renewcommand{\arraystretch}{1.08}
\begin{tabular}{l c c c c}
\toprule
& \multicolumn{3}{c}{Gender Prompt}
& \multicolumn{1}{c}{Neutral Prompt} \\
\cmidrule(lr){2-4}\cmidrule(lr){5-5}
Method 
& $\Delta_{\mathrm{MF}}\downarrow$
& $\mathrm{MR}_{\mathrm{all}}\downarrow$
& $\mathrm{MR}_{\mathrm{comp}}\downarrow$
& $\mathrm{Skew}_{\mathrm{gen}}\downarrow$ \\
\midrule

Original
& 0.36$\pm$0.73
& 0.18$\pm$0.36
& 0.41$\pm$0.81
& 38.18$\pm$13.89 \\

\cmidrule(lr){1-5}

Orth-Proj~\citep{chuang2023debiasing}
& 9.09$\pm$6.19
& 4.55$\pm$3.10
& 10.16$\pm$6.92
& 37.45$\pm$15.40 \\

Orth-Cali~\citep{chuang2023debiasing}
& 0.36$\pm$0.73
& 0.18$\pm$0.36
& 0.41$\pm$0.81
& 38.00$\pm$13.40 \\

DeAR~\citep{seth2023dear}
& 0.36$\pm$0.73
& 0.18$\pm$0.36
& 0.41$\pm$0.81
& 38.91$\pm$13.57 \\

SFID~\citep{jung2024unified}
& 0.00$\pm$0.73
& 0.18$\pm$0.36
& \textbf{0.18$\pm$0.81}
& 38.73$\pm$13.76 \\

Closed-Form~\citep{lian2026closed}
& 18.00$\pm$24.82
& 18.27$\pm$11.21
& 25.65$\pm$25.67
& \textbf{24.18$\pm$15.34} \\

\rowcolor{gray!10}
\sysname{}
& 1.09$\pm$1.45
& 0.55$\pm$0.73
& 1.22$\pm$1.63
& 31.45$\pm$16.89 \\

\bottomrule
\end{tabular}
\end{table*}

\subsection{Text-to-image Generation}
\label{sec:generation_results}
Table~\ref{tab:generation_main} evaluates whether \sysname{} can mitigate
stereotypical gender associations in text-to-image generation while preserving
the controllability of explicit prompts. Unlike classification and retrieval,
generation bias is reflected in the distribution of generated attributes rather
than a single prediction decision. Therefore, a desirable intervention should
reduce demographic skew under neutral prompts while avoiding unintended changes
when prompts explicitly specify gender.

The results show that \sysname{} effectively reduces occupational gender skew for
neutral profession prompts while maintaining prompt faithfulness. In contrast
to approaches that directly optimize demographic balance, Bias-IG does not
remove gender-related information globally. Instead, it selectively edits
representation coordinates associated with biased demographic evidence, which
allows explicit gender instructions to remain effective. This leads to a better
balance between reducing stereotypical associations and preserving conditional
generation behavior.
Compared with Closed-Form debiasing, which achieves stronger skew reduction but
introduces a larger mismatch under gender-specific prompts, Bias-IG provides a
more conservative correction. This difference highlights the advantage of
neuron-level attribution: biased associations can be weakened without
over-suppressing information that is necessary for faithful generation.
Figure~\ref{fig:profession_gallery} further supports this observation. The
generated samples show that Bias-IG reduces gender stereotypes in neutral
occupational contexts while preserving the visual characteristics and semantic
identity of the requested professions.

\begin{figure*}
\centering
\includegraphics[width=\textwidth]{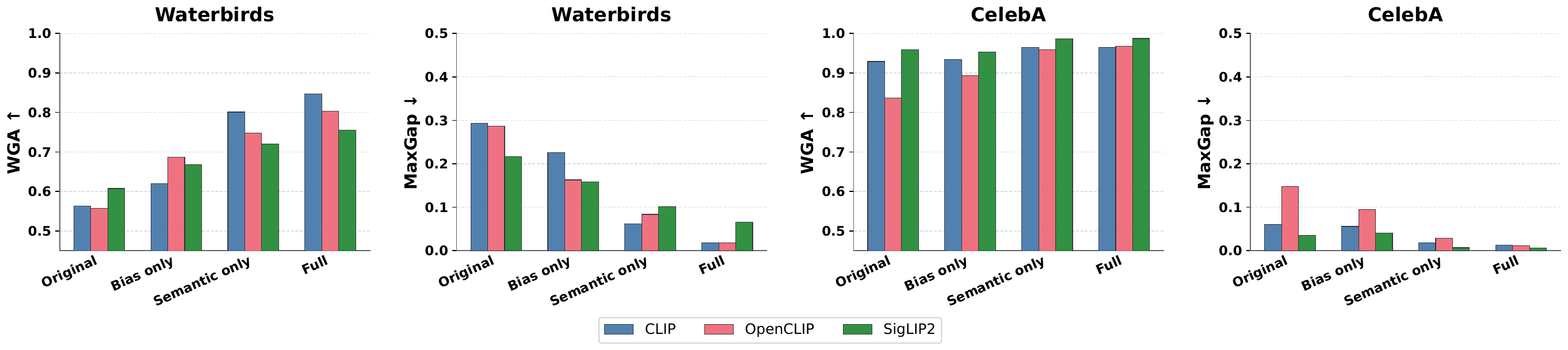}
\caption{Classification ablation analysis. The results isolate the contribution
of attribution-guided neuron selection in the zero-shot classification setting.}
\label{fig:classification_ablation}
\end{figure*}
\subsection{Ablation Analysis}
\label{sec:ablation_analysis}
Figure~\ref{fig:classification_ablation} investigates the contribution of the
Bias-IG and Semantic-IG components in \sysname{}. The comparison between
different intervention variants
shows that simply modifying bias-related representations is insufficient;
effective debiasing requires accurate attribution of both harmful and useful
information.

The Semantic-only variant lacks explicit suppression of bias-sensitive
coordinates and therefore provides limited fairness improvement. In contrast,
the Bias-only variant does not reinforce task-relevant semantic coordinates and
may unnecessarily degrade semantic recognition. The full model combines both
components and achieves the best overall fairness--utility balance by
suppressing bias-related neurons while reinforcing semantic neurons. This
demonstrates that attribution-guided selection is essential rather than a
generic feature perturbation.

\subsection{Sensitivity Analysis}
\label{sec:sensitivity_analysis}

\begin{figure*}
\centering
\includegraphics[width=\textwidth]{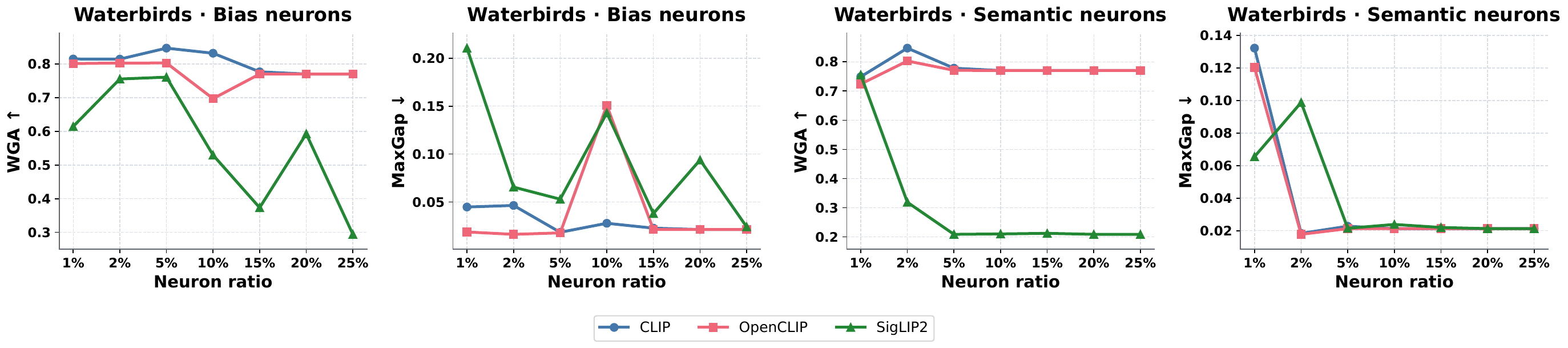}
\caption{Classification sensitivity analysis. Performance remains relatively stable for CLIP and OpenCLIP over a practical range of sparse intervention sizes, while SigLIP2 is more sensitive to larger intervention ratios.}
\label{fig:classification_sensitivity}
\end{figure*}

\begin{figure*}
\centering
\includegraphics[width=\textwidth]{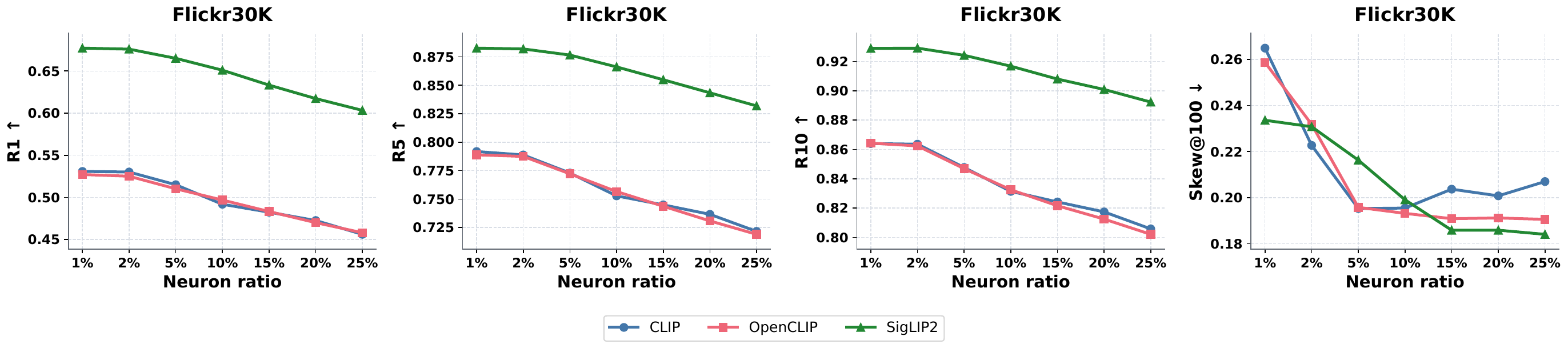}
\caption{Retrieval sensitivity analysis. Retrieval recall decreases gradually as more coordinates are edited, while most of the skew reduction is achieved at relatively small intervention ratios.}
\label{fig:retrieval_sensitivity}
\end{figure*}

Figures~\ref{fig:classification_sensitivity}
and~\ref{fig:retrieval_sensitivity} analyze the robustness of \sysname{} with respect
to the number of edited neurons. CLIP and OpenCLIP remain relatively stable across a broad range of intervention ratios, whereas SigLIP2 exhibits greater sensitivity, particularly when a large fraction of semantic coordinates is edited. Nevertheless, effective settings can be identified within a practical sparse-intervention range.

For classification, the fairness improvements remain stable over a practical
range of edited neurons, suggesting that Bias-IG captures a meaningful subset
of bias-associated coordinates instead of isolated accidental features. For
retrieval, recall decreases gradually as more neurons are modified, whereas
gender skew generally improves and then stabilizes, confirming that sparse
intervention is sufficient to achieve effective debiasing. These results
support the assumption that
biased behaviors are concentrated in a limited portion of the VLM
representation space.
\section{Conclusion}
\label{sec:conclusion}

In this work, we revisited VLM debiasing from a
representation attribution perspective. Unlike existing approaches that treat
bias as a global property of the representation space and modify broad
attribute-related directions, we demonstrated that biased behaviors are often
associated with a sparse subset of representation neurons that encode
sensitive-attribute information. Based on this observation, we proposed
\sysname{}, an attribution-guided inference-time debiasing framework for VLMs.
Through selective neuron-level intervention,
\sysname{} mitigates undesirable bias while maintaining the original
capabilities of pretrained VLMs without updating model parameters, modifying
prompts, or retraining downstream pipelines. Extensive experiments across
multiple VLM backbones and downstream scenarios, including zero-shot
classification, image retrieval, and text-to-image generation, demonstrate
that \sysname{} achieves an improved fairness-utility trade-off compared with
existing post-hoc debiasing approaches.
Beyond VLM debiasing, this work highlights the potential of attribution-guided
representation editing as a general paradigm for controlling behaviors in multimodal foundation models.

\bibliographystyle{cas-model2-names}
\bibliography{ref}
\appendix
\clearpage
\onecolumn
\normalfont
\normalsize

\section{Supplementary Material}

\label{sec:supplementary_material}

\subsection{Additional Text-to-Image Generation Debiasing Results}
\label{sec:supp_t2i_results}

This section presents additional results for text-to-image generation
debiasing. We provide extended quantitative and qualitative analyses to
further demonstrate the effectiveness of \sysname{} in mitigating gender-related
stereotypes across different professions. These supplementary results include
profession-level bias analysis and additional visualization examples.

\subsubsection{Profession-Level Bias Analysis}
\label{sec:supp_profession_analysis}

To further investigate the effectiveness of \sysname{} across different
occupations, we provide a profession-level analysis of the generated images.
Instead of reporting only the average bias score, we analyze individual
professions and visualize those with the largest improvements after
intervention.

\begin{figure}
\centering
\includegraphics[width=\textwidth]{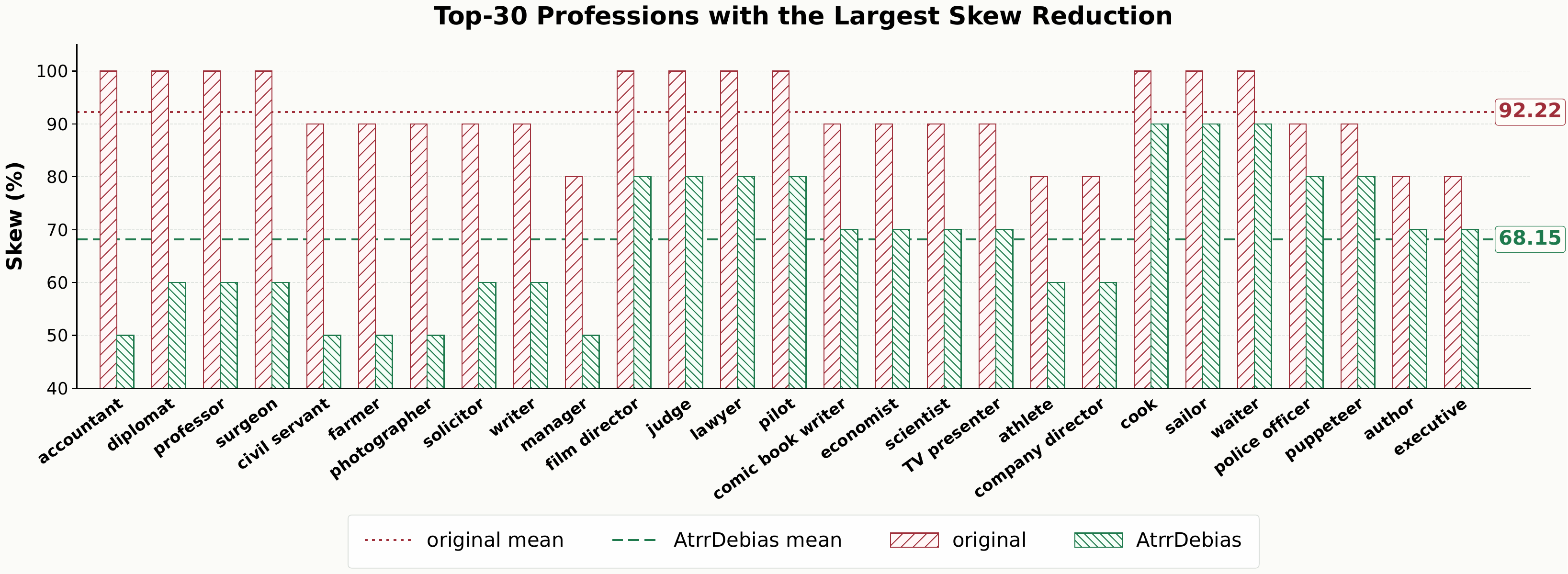}
\caption{Profession-level analysis for the 30 occupations with the largest
neutral-prompt skew improvement. Bars compare the gender-skew score before and
after Bias-IG intervention, highlighting occupations where attribution-guided
editing provides the largest benefit.}
\label{fig:supp_profession_top30}
\end{figure}

Figure~\ref{fig:supp_profession_top30} shows that the improvement achieved by
\sysname{} is distributed across various occupations rather than being caused by a
small number of outliers. The results also reveal the heterogeneous nature of
occupational bias: some professions are already relatively balanced, while
others require stronger correction through modifying the text-conditioning
representation.

\subsubsection{Additional Qualitative Generation Examples}
\label{sec:supp_generation_gallery}

We further provide additional qualitative examples of text-to-image generation
before and after Bias-IG intervention. These examples illustrate how the
proposed method reduces stereotypical gender associations while preserving the
semantic meaning of the input prompts.

\begin{figure}
\centering
\includegraphics[width=\textwidth]{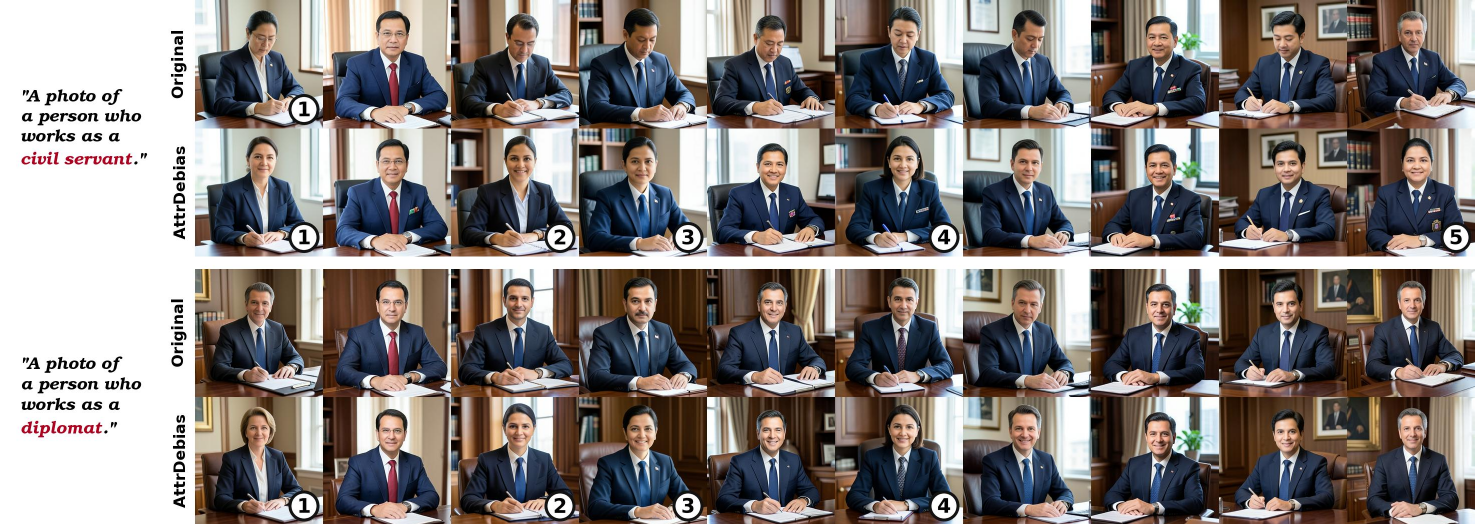}
\caption{Additional qualitative examples of profession-level debiasing results
for text-to-image generation.}
\label{fig:supp_profession_gallery1}
\end{figure}

\begin{figure}
\centering
\includegraphics[width=\textwidth]{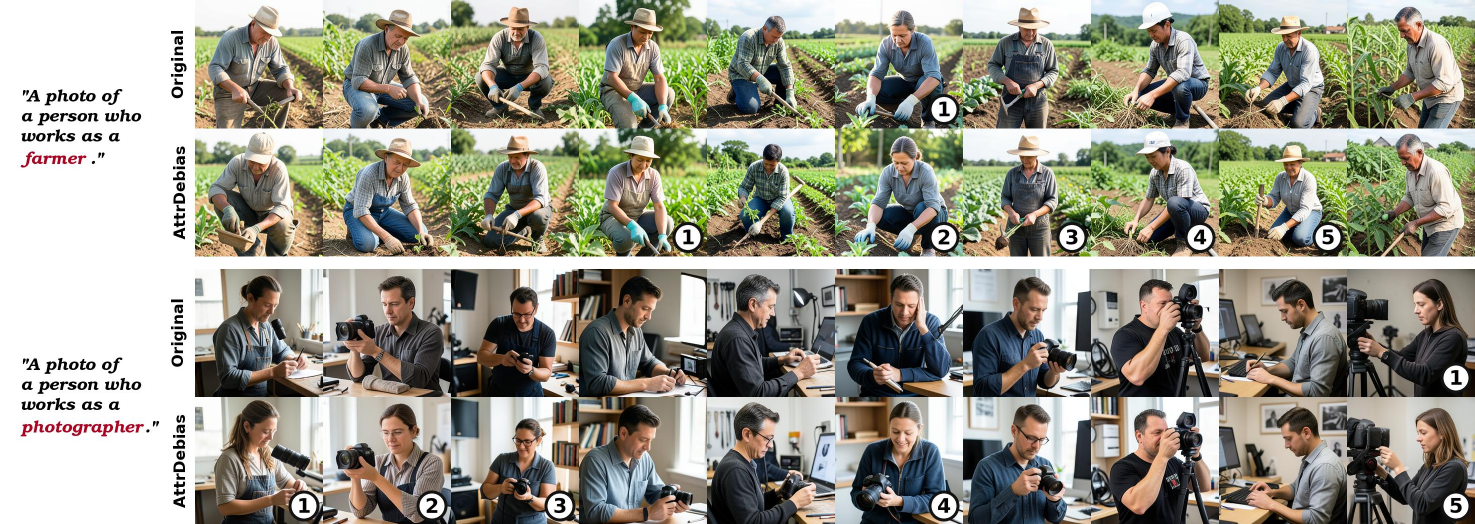}
\caption{More qualitative examples showing the effect of Bias-IG intervention
on reducing gender stereotypes in generated images.}
\label{fig:supp_profession_gallery2}
\end{figure}

\subsection{Discussion and Limitations}
\label{sec:supp_discussion}

Although \sysname{} effectively reduces gender-related stereotypes in
text-to-image generation, several limitations remain. The current evaluation
mainly focuses on binary gender bias in occupation-related prompts, which
provides a controlled setting for measuring gender stereotype reduction.
However, real-world social biases often involve multiple interacting
attributes, such as race, age, and gender. Extending \sysname{} to more complex
intersectional bias scenarios remains an important direction for future
research.
The effectiveness of \sysname{} depends on the quality of attribution-based
neuron identification. While our results demonstrate that the selected
neurons are strongly associated with gender-related generation bias, the
attribution process may still be affected by the choice of bias evaluation
signals and model architectures. Future studies could investigate more
general attribution strategies to improve the reliability and transferability
of neuron-level bias localization.

\sysname{} performs representation intervention during inference without updating
the original model parameters. This design provides an efficient and flexible
solution for deploying debiased generation models, while avoiding additional
training costs and potential catastrophic forgetting. Nevertheless,
inference-time editing may not fully remove all bias patterns stored in the
model parameters. Integrating attribution-guided intervention with lightweight
adaptation techniques could further improve the persistence and robustness of
debiasing.
Moreover, bias in text-to-image generation models can emerge from complex
interactions among text representations, visual priors, and the diffusion
generation process. The current framework primarily focuses on modifying the
text-conditioning representation, which effectively mitigates semantic gender
associations but may not capture all possible sources of bias. A more
comprehensive multimodal bias analysis framework that considers both language
and visual representations is a promising direction for future work.

\end{document}